\documentclass[10pt,letterpaper]{article}
\usepackage[T1]{fontenc}
\usepackage{color}
\usepackage[numbers,square]{natbib}
\usepackage[textwidth=5.5in,textheight=9in,top=1in]{geometry}
\usepackage{graphicx,booktabs,array,amsmath,iftex}
\usepackage{hyperref}
\definecolor{ink}{rgb}{0,0.08,0.45}

\makeatletter
\renewcommand{\normalsize}{%
  \@setfontsize\normalsize{10}{10.95}%
  \abovedisplayskip=7pt plus 2pt minus 5pt
  \abovedisplayshortskip=0pt plus 3pt
  \belowdisplayskip=\abovedisplayskip
  \belowdisplayshortskip=4pt plus 3pt minus 3pt}
\normalsize
\AtBeginDocument{\setlength{\baselineskip}{12pt}}
\renewcommand{\small}{%
  \@setfontsize\small{9}{10}%
  \abovedisplayskip=6pt plus 1.5pt minus 4pt
  \abovedisplayshortskip=0pt plus 2pt
  \belowdisplayskip=\abovedisplayskip
  \belowdisplayshortskip=3pt plus 2pt minus 2pt}
\renewcommand{\footnotesize}{\@setfontsize\footnotesize{9}{10}}
\renewcommand{\large}{\@setfontsize\large{12}{14}}

\renewcommand{\section}{\@startsection{section}{1}{0pt}%
  {-2ex plus -.5ex minus -.2ex}{1.5ex plus .3ex minus .2ex}{\large\bfseries\raggedright}}
\renewcommand{\subsection}{\@startsection{subsection}{2}{0pt}%
  {-1.8ex plus -.5ex minus -.2ex}{.8ex plus .2ex}{\normalsize\bfseries\raggedright}}
\renewcommand{\paragraph}{\@startsection{paragraph}{4}{0pt}%
  {1.5ex plus .5ex minus .2ex}{-1em}{\normalsize\bfseries}}

\renewenvironment{table}{%
  \setlength{\abovecaptionskip}{0pt}\setlength{\belowcaptionskip}{7pt}%
  \@float{table}}{\end@float}

\renewcommand{\@listi}{\leftmargin=\leftmargini}

\newcommand{\nextauthor}{%
  \end{tabular}\hfil\linebreak[0]\hfil%
  \begin{tabular}[t]{c}\bfseries\rule{0pt}{24pt}\ignorespaces}
\renewcommand{\maketitle}{%
  \thispagestyle{empty}%
  \vbox{\vskip .1in\centering
    {\fontsize{17.28}{20}\bfseries\@title\par}
    \begin{tabular}[t]{c}\bfseries\rule{0pt}{24pt}\@author\end{tabular}%
    \vskip .3in minus .1in}%
  \enlargethispage{-.68066pt}}
\makeatother
\renewenvironment{abstract}{\begin{quote}\textbf{Abstract:}}{\par\vskip 1ex\end{quote}}
\newcommand{\keywords}[1]{\begin{quote}\textbf{Keywords:} #1\end{quote}}

\hypersetup{
  colorlinks,allcolors=ink,pdfview=FitH,pdfpagemode=UseNone,
  pdftitle={What Can a Robot Teach Itself in Simulation Between Real-World Trials?},
  pdfauthor={Jie Lu, Wei Bai},
  pdfsubject={Robotic assembly and autonomous experimentation in simulation},
  pdfkeywords={Robotic assembly, autonomous task design, sim-to-real transfer}}
\title{What Can a Robot Teach Itself in Simulation\\Between Real-World Trials?}
\author{Jie Lu\\[2pt]
  \normalfont Motphys\\[1pt]
  \normalfont\small\href{mailto:jauixr7@gmail.com}{\texttt{jauixr7@gmail.com}}
  \nextauthor
  Wei Bai\\[2pt]
  \normalfont Motphys\\[1pt]
  \normalfont\small\href{mailto:bwmotphys@gmail.com}{\texttt{bwmotphys@gmail.com}}}

\begin{document}
\ifXeTeX\fi
\maketitle
\begin{figure}[!ht]
\centering
\includegraphics[width=0.75\linewidth]{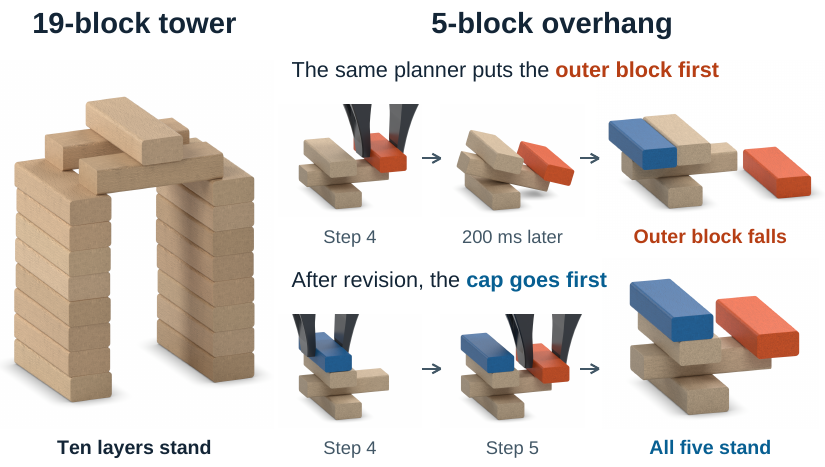}
\caption{Two tests by one agent, shown on independent simulation layouts. The beam tips within 200\,ms of the fourth opening command. Placing the blue cap before the orange block keeps it level.}
\label{fig:hero}
\end{figure}

\begin{abstract}
Once a robot passes every routine test, what should it practice next? We gave language model agents a working block assembly controller and a physics simulator calibrated from routine robot motions. Between physical trials, the agents designed new structures, examined simulated failures, and revised the code without demonstrations.

In six independent runs, agents designed overhangs that balanced when complete but had no stable layer-by-layer build order at the specified positions. In every run, the first such test coincided with the first round-end program allowing an early counterweight; revised programs also added relative placement adjustments within tolerance. On unfamiliar structures at risk of collapse, the six frozen programs completed 15/24 builds versus 0/28 for the starting controller and programs developed on preset or random tasks. In matched reruns on three structures, disabling early counterweighting or relative placement adjustments cut success from 16/18 to 0/18. Two revised programs ran unchanged on a physical robot arm without a language model, completing 7/12 at-risk builds versus 0/6 for the starting controller. All six control builds succeeded.
\end{abstract}

\section{Introduction}

In one round of simulated practice, a language model agent designed both tests in Figure~\ref{fig:hero}. The robot built the 19-block tower in all four trials and toppled the five-block overhang in both trials.

The agent used the tower to check that the robot could still build tall structures and to count requests for more blocks. The overhang exposed a gap in the planner. Both structures balance when complete, but finishing the third layer of the overhang pushes the load center past the edge of the foot. The cap already has a seat on the inner block. Placing it early keeps the beam level while the arm returns to finish the layer below. The controller never considered this move.

In 1973, describing hand-coded counterweight routines in BUILD, Fahlman envisioned a planner that could devise the tricks it needed and ``add these to its repertoire for future use''~\cite[p.~125]{fahlman1973planning}. How might a robot discover which trick it needs? Physical trials require supervision and manual resets. A simulator can support hundreds of experiments between visits to the workbench. Their value depends on which experiments the robot runs.

We let agents inspect an existing controller, design tests, and decide which code changes to keep. Other agents worked on preset or randomly generated tasks under the same trial budgets. We ask which limitations the agents repeatedly uncover and how they revise the code. We then test whether the resulting decisions transfer to unfamiliar structures, whether successful builds depend on those decisions, and whether the same code can execute them on a physical arm.

\section{Related work}

\paragraph{Stability-aware robotic assembly.}
Fahlman's BUILD used hand-coded routines for temporary counterweights~\cite{fahlman1973planning}. Subsequent work analyzed how paths and sequence govern stability~\cite{rakshit2013influence}, coupled symbolic planning with equilibrium checks~\cite{ahmad2019formal,ahmad2023hybrid}, unified task and motion planning~\cite{garrett2021integrated}, and studied vision-based stacking, observation-driven assembly, and continuous placement adjustment~\cite{lee2021beyond,chabal2022assembly,vallat2026covering}. Here the counterweight stays in the finished build. We study how agents extend a planner that initially considers placements only on the lowest unfinished layer.

\paragraph{Automated task design and sim-to-real practice.}
Beyond domain randomization~\cite{tobin2017domain}, dynamics adaptation~\cite{chebotar2019closing,lim2022real2sim2real}, and scene reconstruction~\cite{torne2024rialto}, agents in a fixed simulator can vary tasks via goal exploration, coevolution, asymmetric self-play, or environment design~\cite{forestier2022intrinsically,wang2019poet,openai2021asymmetric,dennis2020paired}, while LLMs synthesize manipulation tasks and curricula~\cite{wang2024gensim,wang2024robogen,liang2025environment}. Our agents inspect the executable controller and design targets using a balance test that checks the completed structure and leaves the build order open.

\paragraph{Programmatic policies and self-improving agents.}
Code can represent robot policies, plans, and spatial objectives~\cite{liang2023code,singh2023progprompt,huang2023voxposer}. Agents can accumulate skills, shape rewards, and write general planners~\cite{wang2023voyager,ma2024eureka,silver2024generalized}. SEAR tracks a program across new scenes~\cite{wang2026sear}, RALLY links code inspection to task proposals~\cite{yoo2026rally}, RATs curates skills through exploration~\cite{zhang2026playful}, and RePract studies recovery from deployment failures~\cite{chen2026repract}. We trace a planning decision from the experiment that revealed why it was needed to its use on unfamiliar structures. We test its role by disabling it in simulation and run the unmodified programs on hardware.
\section{Autonomous simulated research between hardware trials}
\label{sec:method}

\begin{figure}[t!]
\centering
\includegraphics[width=0.88\linewidth]{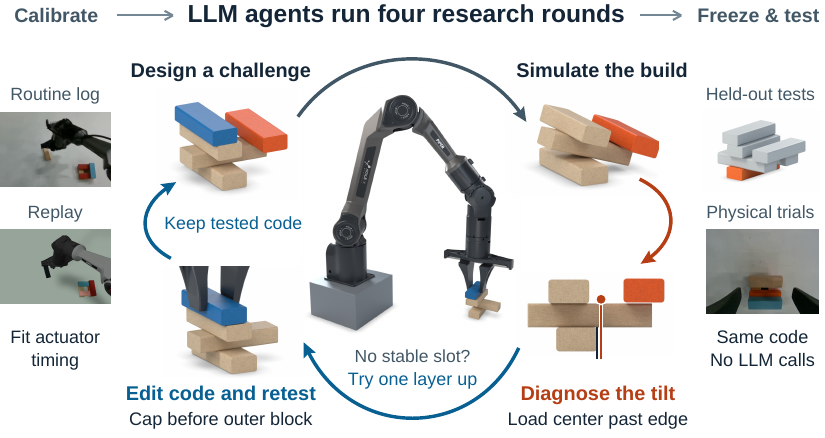}
\caption{The research loop. In round three of the first two-agent run (D4-01), one agent diagnosed the tilt and the other revised the planner. Frozen programs run without a language model in simulation and on hardware.}
\label{fig:method}
\end{figure}

\paragraph{Platform, baseline controller, and calibration.}
A six-axis PiPER arm builds with identical wooden blocks ($78.1\times25.7\times15.0$\,mm). All runs start from the same field-tested Python controller (D0). It detects loose blocks in an overhead image, chooses a site and grasps, avoids obstacles, and ranks placements by local support within each layer. It always finishes a layer before starting the next.

We replayed a routine six-block tower recording in MotrixSim~\cite{motrixsim2026} to calibrate joint response times, gripper delay, and scene appearance. Friction, density, and grip force stayed fixed. On a held-out tower recording, root mean squared tool position error fell from 4.045 to 3.485\,mm (Appendix~\ref{app:cal}). Neither recording contained an overhang.

\paragraph{Task design and program selection.}
Agents receive geometric constraints and a test of the \emph{completed} stack. A linear program checks force and moment balance over contact regions shrunk by 10\%~\cite{whiting2009procedural}. No build order or demonstration is given.

All four groups had equal trial budgets, with three independent runs per group and four rounds per run (Figure~\ref{fig:method}). One group used preset tasks (D1) and another drew random tasks from four families (D2). In self-directed practice, one agent designed challenges and revised the policy (D3) or two agents split those roles (D4). Run numbers (01--03) follow the group code.

The challenge agent can probe the incoming program up to eight times, inspect its code, and review images, scores, and block poses recorded at 100\,Hz. It submits two targets, failure estimates, and a note. The policy agent decides which ideas to pursue, edits the code, runs up to sixteen tests, and selects a version. A revision needs a scored trial on that exact source or the incoming program is retained.

\paragraph{Freezing and independent evaluation.}
After four rounds, an independent evaluator runs each frozen program in isolation. The program sees only target geometry, overhead images, calibration, and robot feedback. Held-out scores never reach the agents. Success requires correct support and geometry, including at most 6\,mm planar error per block after alignment, and 0.5\,s of stability after withdrawal (Appendix~\ref{app:protocol}).
\section{Autonomous experiment design and capability evolution}
\label{sec:discovery}

\subsection{Routine saturation versus targeted failure discovery}

All 13 programs passed every trial on eight new routine structures and four original benchmarks. On the eight new tasks, mean action time fell from 77.5\,s for the starting controller to 60.9\,s with preset practice and 65.7\,s with random practice (Appendix~\ref{app:dev}).

For each submission we enumerated all layer-by-layer orders and checked whether the stack balanced at the specified positions after each placement. All 512 orders passed this test for the tower in Figure~\ref{fig:hero}. Neither order passed for the overhang.

Every order was feasible on every preset and random target. Self-directed runs used fewer blocks on average, yet order mattered for 20 of 48 targets. For 13, no layer-by-layer order was feasible. Probes failed in 105/192 self-directed trials and 9/192 preset or random trials (Table~\ref{tab:practice}).

\begin{table}[t!]
\centering\footnotesize
\caption{Feasible layer-by-layer orders for 24 targets per group. Failed probes include repeated trials and tests of targets the agents did not submit.}
\label{tab:practice}
\begin{tabular*}{\linewidth}{@{\extracolsep{\fill}}lccccc@{}}
\toprule
 & & \multicolumn{3}{c}{Feasible layer-by-layer orders} & \\
\cmidrule(lr){3-5}
Task source & Mean blocks & All & Some & None & Failed probes \\
\midrule
Preset (D1) & 11.6 & 24 & 0 & 0 & 7/96 \\
Random (D2) & 10.2 & 24 & 0 & 0 & 2/96 \\
One agent (D3) & 7.9 & 13 & 4 & 7 & 56/96 \\
Two agents (D4) & 7.2 & 15 & 3 & 6 & 49/96 \\
\bottomrule
\end{tabular*}
\end{table}

\subsection{Co-evolution of challenges and planner repertoire}

\begin{figure}[t!]
\centering
\includegraphics[width=0.98\linewidth]{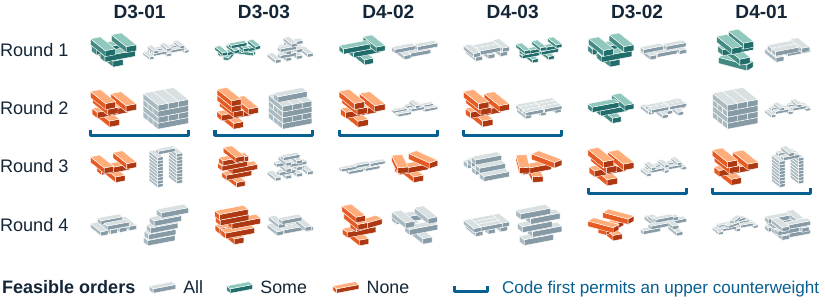}
\caption{All 48 self-directed targets. Orange indicates that no layer-by-layer order balances at the specified positions. Brackets mark the first round-end programs that allowed an early counterweight.}
\label{fig:rounds}
\end{figure}

Figure~\ref{fig:rounds} aligns the 48 submissions with saved round-end programs. In round one, all six runs produced a target for which only some layer-by-layer orders worked and added a balance check within a layer. In each run, the first target with \emph{no} feasible layer-by-layer order coincided with the first round-end program that allowed an early counterweight. This happened in round two in four runs and round three in two.

We retested the 48 submissions on fresh layouts of loose blocks. The incoming programs failed 40 builds. The corresponding round-end programs completed all 48. The final programs retained all 31 repairs from the first three rounds (Appendix~\ref{app:code}).

\subsection{From physical diagnosis to convergent search strategies}
\label{sec:why}

In round three of the first two-agent run, the challenge agent examined both overhang failures from the opening example. At the fourth opening command, the combined center of mass of the three blocks above the foot lay about 2.5\,mm past its edge. The agent checked that placing the cap first would bring the load center inside the edge and leave room for the gripper to return.

The agent's note pinpointed a balance check that ran only when multiple slots remained. The policy agent extended the check to the last slot. When no placement balanced, the new code searched one layer up, checking support and clearance for the return move. The first edit passed both retests. At withdrawal onset, maximum tilt among the three upper blocks fell from about $16^\circ$ to below $0.03^\circ$ (Figure~\ref{fig:balance}, Appendix~\ref{app:tilt}).

The agents implemented five searches, from one-layer lookahead to depth-first search (Table~\ref{tab:first}). On each run's first overhang with no feasible layer-by-layer order, the revised planner moved the fourth placement up one layer. On fresh layouts, all six failures became successes.
\section{Transfer to unfamiliar structures and code interventions}
\label{sec:transfer}

\subsection{Does the planner change its decisions when the support moves?}

\begin{figure}[t!]
\centering
\includegraphics[width=0.90\linewidth]{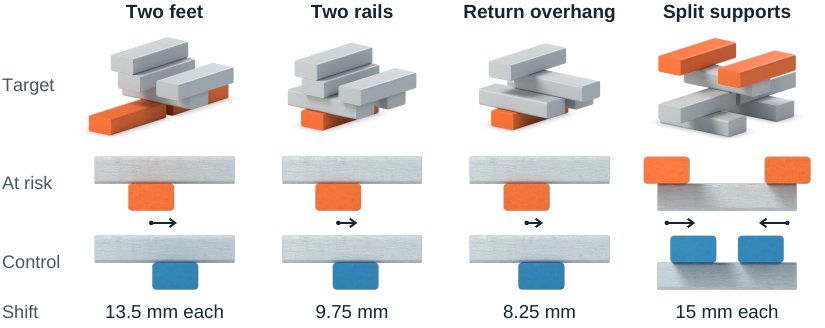}
\caption{The four at-risk structures and side views of each critical contact. Arrows show the shift to the control at a common scale. The two feet in the first pair overlap in projection.}
\label{fig:targets}
\end{figure}

We designed four unfamiliar pairs of structures and locked them before testing (Figure~\ref{fig:targets}, Appendix~\ref{app:transfer}). The two targets in each pair share a layout of loose blocks and differ in one geometric parameter. Both balance when complete. At the specified positions, no layer-by-layer order works for the \emph{at-risk} target and every such order works for its \emph{control}.

\begin{table}[t!]
\centering\footnotesize
\caption{Independent transfer successes (one trial per frozen program and target; 104 trials).}
\label{tab:transfer}
\begin{tabular*}{\linewidth}{@{\extracolsep{\fill}}lcccccc@{}}
\toprule
& \multicolumn{5}{c}{At risk} & Control\\
\cmidrule(lr){2-6}
Structure & Starting & Preset & Random & One agent & Two agents & All \\
\midrule
Two feet & 0/1 & 0/3 & 0/3 & 3/3 & 3/3 & 0/13 \\
Two rails & 0/1 & 0/3 & 0/3 & 2/3 & 3/3 & 13/13 \\
Return overhang & 0/1 & 0/3 & 0/3 & 2/3 & 2/3 & 13/13 \\
Split supports & 0/1 & 0/3 & 0/3 & 0/3 & 0/3 & 13/13 \\
\midrule
Total & 0/4 & 0/12 & 0/12 & 7/12 & 8/12 & 39/52 \\
\bottomrule
\end{tabular*}
\end{table}

Programs developed on self-directed tasks completed 15/24 at-risk builds. The starting controller and the six programs developed on preset or random tasks completed 0/28 (Table~\ref{tab:transfer}).

On \emph{Two feet} and \emph{Two rails}, an extra foot or rail moved the critical decision from step four to step five. All six self-directed programs placed the cap early on both at-risk structures and reverted to layer-by-layer order on the controls. They completed 11 of the 12 at-risk builds. On the Two feet control, all 13 programs placed the outer block first on layer three. Every stack tipped at release despite static feasibility.

On \emph{Return overhang}, the cap itself rests on the projecting block. The gripper must release that block first, so changing the order alone cannot solve the task. Four programs succeeded by shifting the foot toward the load and the load back toward the foot. On \emph{Split supports}, either top block destabilizes the beam if placed first. A coordinated shift of the posts and one top block admits a static solution within tolerance, but no program completed the build (Appendix~\ref{app:transfer}).

\subsection{What happens when the planner must finish each layer?}
\label{sec:ablation}

For each of the three pairs with at-risk successes, we disabled one planning decision in a copy of each self-directed program. We reran both versions on the same scenes, giving 36 matched comparisons (Table~\ref{tab:ablation}, Appendix~\ref{app:edits}).

\begin{figure}[t!]
\centering
\includegraphics[width=0.92\linewidth]{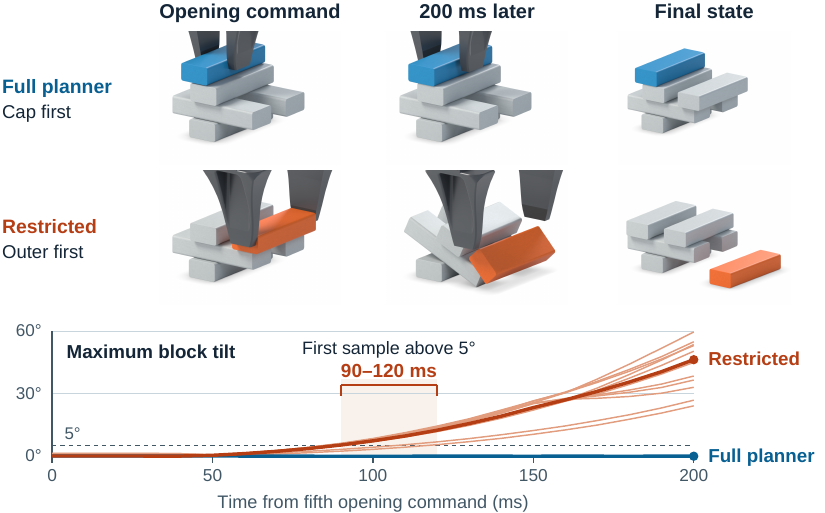}
\caption{Step five on Two rails with the program from the first two-agent run (D4-01, dark curves). Light curves show the other eleven matched comparisons on Two feet and Two rails. Shading spans the first samples above $5^\circ$ in the restricted runs.}
\label{fig:tilt}
\end{figure}

\begin{table}[t!]
\centering\footnotesize
\caption{Completed builds in matched reruns of the full and modified programs.}
\label{tab:ablation}
\begin{tabular*}{\linewidth}{@{\extracolsep{\fill}}llcccc@{}}
\toprule
& & \multicolumn{2}{c}{At risk} & \multicolumn{2}{c}{Control} \\
\cmidrule(lr){3-4}\cmidrule(l){5-6}
Structure & Rule removed & Full & Removed & Full & Removed \\
\midrule
Two feet & Early counterweight & 6/6 & 0/6 & 0/6 & 0/6 \\
Two rails & Early counterweight & 6/6 & 0/6 & 6/6 & 6/6 \\
Return overhang & Placement offsets & 4/6 & 0/6 & 6/6 & 6/6 \\
\midrule
Total & & 16/18 & 0/18 & 12/18 & 12/18 \\
\bottomrule
\end{tabular*}
\end{table}

On Two feet and Two rails, we restricted selection to the lowest unfinished layer and kept placement adjustments active. This changed the fifth placement from the cap to the outer block in all twelve at-risk trials. Each restricted stack tilted past $5^\circ$ within 90--120\,ms of opening. With the full planners, tilt stayed below $0.22^\circ$ for the next second (Figure~\ref{fig:tilt}). All twelve full builds succeeded and all twelve restricted builds failed. Control outcomes were unchanged.

The full programs reproduced 35 of 36 transfer outcomes. With the program from the third single-agent run, the Two rails stack tipped in the initial test. The rerun succeeded (Appendix~\ref{app:intervention}).

\subsection{When the counterweight has nowhere to rest}
\label{sec:offsets}

\begin{figure}[t!]
\centering
\includegraphics[width=0.76\linewidth]{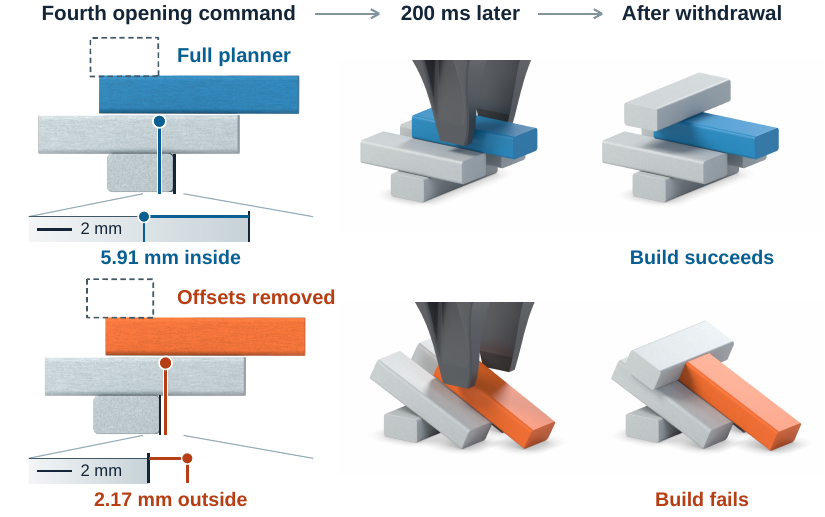}
\caption{Return overhang in simulation with the program from the first single-agent run (D3-01). Shifting the foot and load toward each other moved the projection from 2.17\,mm outside to 5.91\,mm inside the edge. Insets magnify the margin $7\times$. Dashed outlines mark the cap.}
\label{fig:offset}
\end{figure}

On Return overhang, we removed relative placement offsets while preserving the planned centroid and orientation. Both versions used the same pick order, slot order, and grasp types. In the four successful builds, the upper load center projected inside the support edge at the fourth opening command. Without offsets it lay outside, and all four stacks tipped (Figure~\ref{fig:offset}). The other two programs failed in both conditions. Table~\ref{tab:margins} gives the measured margins for all six pairs.

Across the three structures, the interventions eliminated all 16 successes in the 18 at-risk reruns and left every control outcome unchanged.

\section{Real-world deployment}
\label{sec:hardware}

\begin{figure}[t!]
\centering
\includegraphics[width=0.81\linewidth]{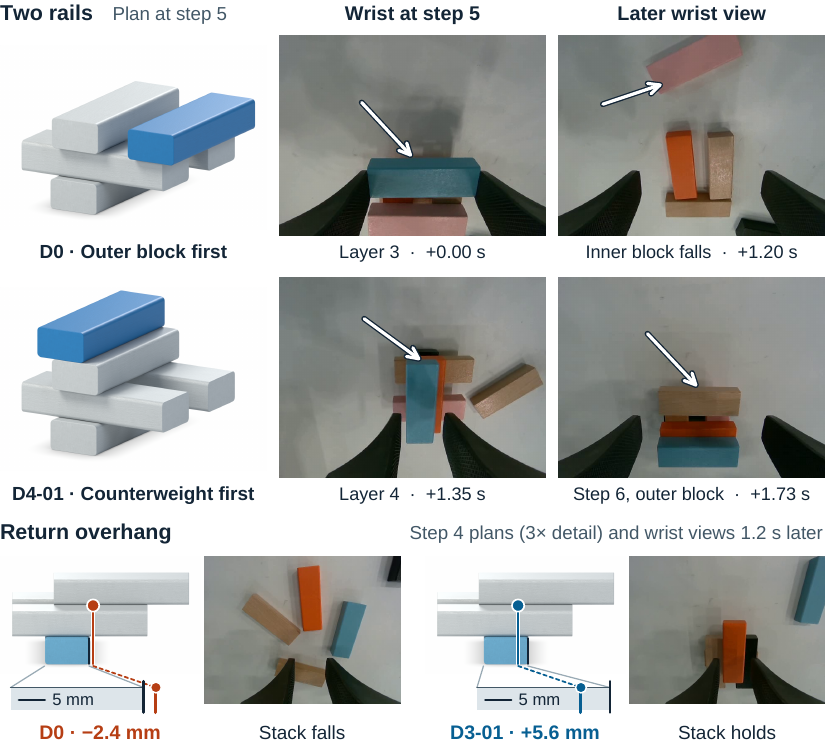}
\caption{Wrist views timed to gripper opening for the controllers in Table~\ref{tab:field}. The diagrams use commanded placements to estimate load centers (dots) and support edges (lines).}
\label{fig:wrist}
\end{figure}

We ran the starting controller (D0) and the frozen programs from the first single-agent (D3-01) and two-agent (D4-01) runs on PiPER without retuning or language model calls. The overhead camera guided execution and a wrist camera recorded the builds (Figure~\ref{fig:wrist}).

On Two rails, the starting controller placed the fifth block on layer three and both blocks on that layer fell. The two-agent program placed the cap before the outer block on the at-risk target and reversed the order on the control. On Return overhang, the single-agent program commanded opposing 4\,mm shifts of the foot and rails, raising the planned margin from $-2.4$ to $+5.6$\,mm. It completed two of three at-risk builds. Figure~\ref{fig:failure} compares two releases with different outcomes at this margin.

Across 24 physical trials, the revised programs completed 7/12 at-risk builds versus 0/6 for the starting controller. All six controls succeeded (Table~\ref{tab:field}). As in simulation (Table~\ref{tab:matrix}), the single-agent program built both at-risk structures and the two-agent program built only Two rails.

\begin{table}[!ht]
\centering\footnotesize
\caption{Successful physical builds (3 attempts per at-risk target, 1 per control; Appendix~\ref{app:hardware}).}
\label{tab:field}
\begin{tabular*}{\linewidth}{@{\extracolsep{\fill}}lcccc@{}}
\toprule
& \multicolumn{2}{c}{At risk} & \multicolumn{2}{c}{Control} \\
\cmidrule(lr){2-3}\cmidrule(l){4-5}
Controller & Two rails & Return overhang & Two rails & Return overhang \\
\midrule
Starting (D0) & 0/3 & 0/3 & 1/1 & 1/1 \\
One agent (D3-01) & 3/3 & 2/3 & 1/1 & 1/1 \\
Two agents (D4-01) & 2/3 & 0/3 & 1/1 & 1/1 \\
\bottomrule
\end{tabular*}
\end{table}

\section{Discussion}

\paragraph{What the agents chose to test.}
The tower tested whether a revision preserved an existing skill. On the overhang, even a perfect ranking of slots within a layer would fail at the specified positions. The agent had to expand the search to the layer above.

\paragraph{What the programs let us test.}
An extra foot or rail moved the critical placement from step four to step five. All six programs adapted to the support geometry, placing the cap early in all 12 at-risk trials and finishing the lower layer first in all 12 controls.

Agents diagnosed collapses from block poses recorded during simulated trials. On hardware, the frozen code used overhead images and robot feedback. In simulation, we could disable a planning decision in the same code and measure how soon the stack tipped.

The Split supports case suggests searching jointly over post and top-block positions. Both the Two feet simulations and the physical trials highlight the need to model motion during release.

\subsection*{Limitations}
All groups shared one model, starting controller, and task guide, with three runs per group. Every preset and random target admitted a layer-by-layer build.

The interventions measure effects on the full controller. Restricting order can change picks and grasps. Removing offsets also removes clearance adjustments. We tested identical blocks, one layout per unfamiliar pair in simulation, and 24 trials on one arm. Tracking poses during release could help distinguish placement errors from gripper disturbances.

\section{Conclusion}
The agents designed overhangs that exposed a limit of layer-by-layer planning missed by routine tests. All six self-directed runs produced planners that could place a counterweight early. Four programs solved Return overhang in simulation by shifting the support and load within tolerance. Both strategies transferred to the robot without a runtime language model. Between physical trials, a robot can discover what to practice in simulation and bring new strategies back to the workbench.
\space
\clearpage
\begingroup
\raggedright
\urlstyle{same}
\setlength{\bibsep}{10pt}
\interlinepenalty=10000
\def\doi#1{\href{https://doi.org/#1}{doi:\nolinkurl{#1}}}

\endgroup

\clearpage
\appendix
\setcounter{table}{0}
\setcounter{figure}{0}
\renewcommand{\thetable}{A\arabic{table}}
\renewcommand{\thefigure}{A\arabic{figure}}
\renewcommand{\theHtable}{A\arabic{table}}
\renewcommand{\theHfigure}{A\arabic{figure}}
\section{Motion calibration}
\label{app:cal}

We fitted the simulator on six-block tower recording \texttt{160225\_011798} (7,408 feedback samples, 7,352 confirmed joint commands, and 641 gripper commands) and validated it on held-out recording \texttt{154946\_993565}. Sent commands were replayed by timestamp, deriving the tool center point (TCP) from forward kinematics.

\begin{figure}[!h]
\centering
\includegraphics[width=\linewidth]{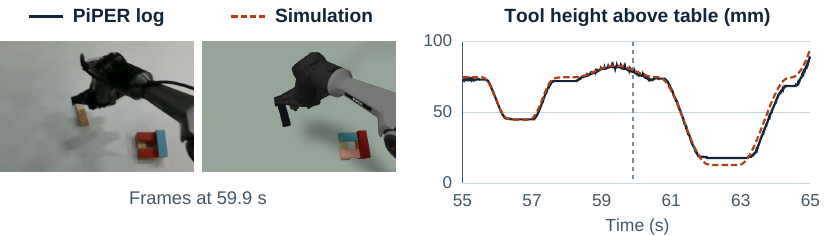}
\caption{Overhead view and replayed tool height on the tuning six-block tower recording near 59.9\,s. Command replay tracks the physical trajectory closely until the sixth grasp descent.}
\label{fig:replay}
\end{figure}

\paragraph{Parameters and replay errors.}

After seven replays the calibration run selected environment parameters \texttt{b7f83eb61bb8}. Servo damping equals position gain times response time. Response times for joints 2, 3, and 6 changed from $(83.60,103.75,133.08)$ to $(87,88,117)$\,ms, while joints 1, 4, and 5 retained $(92.42,100,106.08)$\,ms. Added gripper delay fell from 84 to 44\,ms with a fixed 25\,ms servo response time.

Study environment \texttt{e5bf4b48e25c} kept these actuator settings along with revised table, lighting, background, and block appearance. Simulation used a 2\,ms step and a table height of $-81.3$\,mm. Contact physics remained fixed throughout: sliding friction 0.6 for table and blocks, block density 600\,kg/m$^3$, and 1\,N gripper force limit.

\begin{table}[!h]
\centering\small
\caption{Root mean squared replay errors over tuning and held-out six-block tower recordings. The held-out recording contains six lifts with consistent jaw contact throughout.}
\label{tab:cal}
\begin{tabular*}{\linewidth}{@{\extracolsep{\fill}}lrrrr@{}}
\toprule
& \multicolumn{2}{c}{Tuning run} & \multicolumn{2}{c}{Held-out run}\\
\cmidrule(lr){2-3}\cmidrule(l){4-5}
Quantity & Initial & Revised & Initial & Revised \\
\midrule
TCP position (mm) & 4.030 & 3.450 & 4.045 & 3.485 \\
TCP orientation (degrees) & 0.915 & 0.816 & 0.907 & 0.792 \\
Joint position (mrad) & 6.341 & 5.956 & 6.152 & 5.773 \\
Jaw width (mm) & 6.047 & 6.022 & 1.923 & 1.840 \\
\bottomrule
\end{tabular*}
\end{table}

The higher jaw-width RMSE on the tuning run (6.022\,mm) reflects an empty sixth grasp and retry on the physical arm where the replayed simulation retained a block (Figure~\ref{fig:replay}); on the held-out recording without empty grasps, jaw-width RMSE was 1.840\,mm.

\clearpage
\section{Tasks, research sessions, and scoring}
\label{app:protocol}

\subsection{Target geometry and static admissibility}

Each target lists layers of $(x,y,\theta)$ poses in millimeters and degrees, with yaw counterclockwise from $+x$ modulo $180^\circ$. Blocks measure $78.1\times25.7\times15.0$\,mm and lie flat at 15\,mm layer intervals. Color, block identity, within-layer order, and global planar pose are unconstrained.

New targets require 4--19 blocks across 2--10 layers, coordinates within $\pm1{,}000$\,mm, a minimum-area bounding rectangle at most 235\,mm long, and root-mean-square radius from the centroid at least 10\,mm. Same-layer overlap is forbidden, interlayer contacts must form a connected graph, intersections exceeding 1\,mm$^2$ must reach 20\,mm$^2$, and each upper block's center must project at least 4\,mm inside the convex hull of its supports.

For completed targets, contact polygons (including table contacts) are shrunk by 10\% toward their vertex means, and a linear program checks whether nonnegative vertical vertex forces balance every block's weight and both horizontal moments~\cite{whiting2009procedural}. For the strictly layer-by-layer feasibility counts in Table~\ref{tab:practice}, we instead test every incremental addition using full contacts, fixed nominal poses, and no external supports.

\subsection{Research isolation and phase budgets}

All development runs used \texttt{gpt-6.3-astra} at \texttt{xhigh} effort with isolated sessions and files. Within each replicate index (01--03), groups shared 128 development layouts with three color variants each. Research workspaces excluded hardware, network access, other groups, evaluation tasks, and scoring source code.

In D4, persistent challenge and policy sessions communicated only through submitted challenges, handoff notes, and a public trial/code archive; D1--D3 used a single session per run. The task guide prohibited task-specific hard-coding and supplied no counterweight or offset recipe.

\begin{table}[!h]
\centering\small
\caption{Per-round resource limits. Token caps cover generated output and reasoning; active time excludes simulator wall-clock waits. Unused allowances expire at phase end.}
\label{tab:budget}
\begin{tabular*}{\linewidth}{@{\extracolsep{\fill}}llrrr@{}}
\toprule
Phase & Code under test & Trials & Tokens & Active time \\
\midrule
Probe & Read-only snapshot & 8 & 12,000 & 600\,s \\
Revise & Editable program & 16 & 20,000 & 1,000\,s \\
\bottomrule
\end{tabular*}
\end{table}

Static admissibility checks were free. Agents submitted two targets and up to 1,600 characters of notes per round. Revision trials could run submitted targets or four common benchmarks. No phase hit its token or active-time cap (Table~\ref{tab:budget}).

\subsection{Controller interface and independent scorer}

Each simulated evaluation invoked \texttt{run(robot)} in a fresh Bubblewrap sandbox. The robot interface returned $640\times480$ overhead BGR frames, four calibration points, grasp height, joint angles, and jaw state. Joint trajectories at 100\,Hz were capped at 0.015\,rad per joint per tick; jaw interpolation ran at 75\,mm/s, followed by 0.3\,s settling after jaw motion and 0.1\,s otherwise. The controller could request additional stock after returning open to its start pose. Ground-truth block poses were exposed only after completed development trials and never during evaluation.

The independent scorer aligns the finished stack in the plane, matches blocks one to one, and permits surplus blocks. Acceptance tolerances are 6\,mm planar position, $7^\circ$ yaw and relative angle, 1.5\,mm height, and $5^\circ$ tilt, preserving all nominal supports with $\ge$2\,mm margin and no same-layer overlap. The gripper must open and withdraw, with $\le$1\,mm drift over the final 0.5\,s. Aborts, protection stops, exceptions, and 600\,s timeouts count as failures.

\clearpage
\section{Study design and routine benchmark saturation}
\label{app:dev}

\subsection{Experimental groups and development usage}

All four groups began from the same field-tuned assembly controller D0 (\texttt{17e76b2a}). Each group ran three independent four-round replicates (01--03): D1 repeated eight preset targets, D2 shuffled two draws per generator from four parametric families, and D3 and D4 ran single- and two-agent self-directed research respectively.

\begin{table}[!h]
\centering\small
\caption{Development usage summed over three runs per group (probe / revise). Tokens are in thousands; times are mean active seconds per phase.}
\label{tab:usage}
\begin{tabular*}{\linewidth}{@{\extracolsep{\fill}}lcccc@{}}
\toprule
Group & Trials & Tokens (k) & Time (s) & Failed probes by run \\
\midrule
D1, preset & 96 / 192 & 111.5 / 184.7 & 201 / 402 & 3, 2, 2 \\
D2, random & 96 / 192 & 110.2 / 197.7 & 216 / 412 & 0, 0, 2 \\
D3, one agent & 96 / 192 & 104.7 / 162.5 & 280 / 363 & 15, 18, 23 \\
D4, two agents & 96 / 188 & 114.1 / 162.4 & 281 / 414 & 10, 19, 20 \\
\bottomrule
\end{tabular*}
\end{table}

The 572 self-directed practice trials (Table~\ref{tab:usage}) are strictly disjoint from 512 formal evaluations: 168 routine, 168 repair, 104 transfer, and 72 intervention trials.

\subsection{Routine evaluation}

All 13 frozen programs passed one shared layout per task across eight unseen routine structures (104/104) and four original benchmarks---tower, stairs, spiral, and bridge (52/52). D0 and D4-01 also passed six layouts each of a 12-block star (12/12). Across all 168 routine builds, maximum planar error was 2.114\,mm with zero empty closures or refills, and none of the eight unseen structures matched or approximated any of 191 recorded development geometries.

Mean action times on unseen routine and original benchmarks were 77.5 / 107.8\,s (D0), 60.9 / 85.6\,s (D1), 65.7 / 91.2\,s (D2), 78.3 / 108.0\,s (D3), and 74.9 / 104.3\,s (D4). Revisions also addressed stability. For example, D2-02 considers a 1.5\,mm inward adjustment when the local support margin falls below 5.5\,mm. None of the D1 or D2 programs completed an at-risk transfer build (Table~\ref{tab:matrix}).

\section{Repairs, diagnosis, and planner revisions}
\label{app:code}

\subsection{Retesting submitted challenges on fresh layouts}

D3 and D4 submitted 48 challenges spanning 47 unique geometries (D3-01 and D4-03 proposed congruent overhangs in round two). Evaluating four checkpoints per challenge on fresh loose-block layouts required 168 distinct executions after deduplicating identical program--target--layout triples (Table~\ref{tab:repair}).

\begin{table}[!h]
\centering\small
\caption{Successes on submitted targets evaluated on fresh loose-block layouts. Retention tracks repairs from rounds 1--3 at the final round-four checkpoint.}
\label{tab:repair}
\begin{tabular*}{\linewidth}{@{\extracolsep{\fill}}lcccccc@{}}
\toprule
Source & D0 & Round start & Round end & Final & Repairs & Retained \\
\midrule
D3 & 4/24 & 4/24 & 24/24 & 24/24 & 20 & 15/15 \\
D4 & 5/24 & 4/24 & 24/24 & 24/24 & 20 & 16/16 \\
\midrule
Total & 9/48 & 8/48 & 48/48 & 48/48 & 40 & 31/31 \\
\bottomrule
\end{tabular*}
\end{table}

D4-01 (round 2) and D4-03 (round 4) each transiently lost and recovered one D0 success, while D4-01 entered round 4 already able to solve one D0 failure, yielding 40 round repairs and 39 net gains over D0. All 13 challenges lacking any feasible layer-by-layer order converted from failure to success.

\clearpage
\subsection{From diagnostic calculation to cross-layer counterweighting}

In D4-01 round 3, the incoming controller built the tower on development layouts 118, 122, 129, and 134. The corresponding refill counts were 2, 5, 1, and 1. The challenge agent submitted the tower as a test of both skill retention and replenishment cost, alongside the overhang that failed on layouts 111 and 116.

\begin{figure}[!h]
\centering
\includegraphics[width=0.95\linewidth]{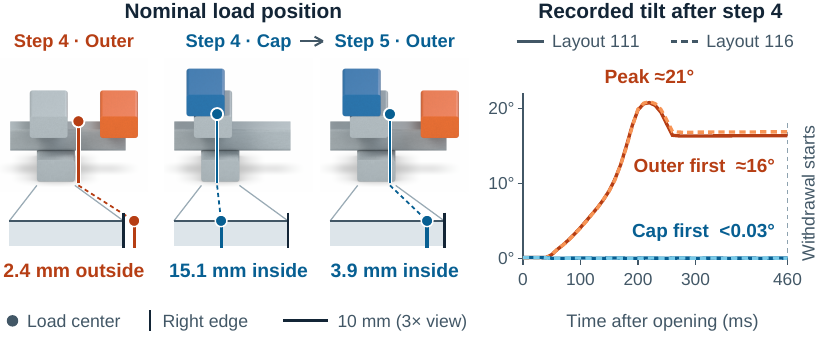}
\caption{D4-01 round-three development case. Left: nominal load centers relative to the foot's right edge. Right: recorded 100\,Hz maximum tilt of the three blocks above the foot across two development layouts (111 solid, 116 dashed) before and after the first ordering revision.}
\label{fig:balance}
\end{figure}

For the overhang, the nominal right edge of the foot lay at $-8.1 + 12.85 = 4.75$\,mm. The beam and both layer-3 blocks had mean $x=(0-13+34.5)/3=7.17$\,mm. At the fourth opening command, the measured load centers lay 2.46 and 2.51\,mm past the foot edge. The agent calculated that placing the cap at $-18$\,mm first would move the nominal mean to $-10.33$\,mm before and $+0.875$\,mm after adding the outer block (Figure~\ref{fig:balance}).

\begin{table}[!h]
\centering\small
\caption{First challenge with zero feasible layer-by-layer orders in each self-directed run, coinciding in every run with the first cross-layer branch in saved source code. Sequences list placement layers on fresh layouts.}
\label{tab:first}
\begin{tabular*}{\linewidth}{@{\extracolsep{\fill}}lcccll@{}}
\toprule
Run & Round & Before & After & Search strategy & Order routine \\
\midrule
D3-01 & 2 & 1--2--3--3 & 1--2--3--4--3 & One layer up & \texttt{placement\_options} \\
D3-02 & 3 & 1--2--3--3--4 & 1--2--3--4--3 & Preview on stall & \texttt{stable\_slots} \\
D3-03 & 2 & 1--2--3--3--4--5 & 1--2--3--4--5--3 & Two load tests & \texttt{placement\_options} \\
D4-01 & 3 & 1--2--3--3--4 & 1--2--3--4--3 & One layer up & \texttt{next\_slots} \\
D4-02 & 2 & 1--2--3--3--4 & 1--2--3--4--3 & Depth first & \texttt{interleave} \\
D4-03 & 2 & 1--2--3--3--4 & 1--2--3--4--3 & Layout preview & \texttt{next\_slots} \\
\bottomrule
\end{tabular*}
\end{table}

D3-01 and D4-01 both verify return clearance; D4-01 also checks two-step balance. D3-03 tests $1.5\times$ incoming block weight before ordinary weight, placing two upper blocks early (Table~\ref{tab:first}). In row order, feasible layer-by-layer fractions for the six round-one order-sensitive submissions were 2/4, 2/4, 24/96, 1/2, 1/2, and 16/48.

\subsection{Diagnostic geometry perturbations during development}

Several agents also ran offline perturbation experiments on block spacing and support overlap. In scene 72, D3-01 shifted the outer blocks of a tightly packed layout by 3.5\,mm. The build order also changed, and the number of placements exceeding $5^\circ$ tilt after 120 ticks fell from nine to zero. D3-02 scaled center coordinates to 96.5\% on two matched layouts, and D4-02 shifted four bridge piers inward by 3\,mm (increasing overlap from 0.85 to 3.85\,mm), passing both modified bridge trials.

\clearpage
\subsection{Source code diff in D4-01 round three}
\label{app:source}

Below are excerpts from \texttt{main.py} in D4-01 (zero-indexed layers, common leading indentation stripped). The incoming round-two snapshot (\texttt{d7a931ee}, lines 328--335) screened candidates from layer three onward only when multiple slots remained:

{\small
\begin{verbatim}
eligible = np.ones(len(pending), dtype=bool)
if level >= 2 and len(pending) > 1:
    for col, idx in enumerate(pending):
        trial = done.copy()
        trial[idx] = True
        eligible[col] = balanced(targets[trial], levels[trial])
    if not eligible.any():
        eligible[:] = True
\end{verbatim}
}

A single remaining slot bypassed equilibrium checks, and if every candidate failed, all were passed through. In the round-three snapshot (\texttt{882c8493}, lines 265--277), \texttt{next\_slots} evaluates all pending slots on the lowest unfinished layer, including the last remaining one:

{\small
\begin{verbatim}
level = levels[~done].min()
layer = levels == level
pending = np.flatnonzero(layer & ~done)

def stable_after(*slots):
    trial = done.copy()
    trial[list(slots)] = True
    return balanced(targets[trial], levels[trial])

eligible = np.ones(len(pending), dtype=bool)
if level >= 2:
    eligible = np.array([stable_after(i) for i in pending])
    if not eligible.any():
\end{verbatim}
}

Inside the fallback branch (lines 279--289), the planner scans unfilled slots one layer up, requiring every underlying support to be placed and at least 8\,mm of estimated release clearance in one grasp orientation for both the upper block and each pending slot, then enforces two-step stability:

{\small
\begin{verbatim}
if stable_after(upper) and any(stable_after(upper, i) for i in pending):
    return [upper]
\end{verbatim}
}

If no upper candidate qualifies, line 291 restores same-layer eligibility while retaining obstruction and travel-cost ranking.

\subsection{Version provenance for development figures}
\label{app:tilt}

Figure~\ref{fig:method} depicts development layout 111. Figure~\ref{fig:balance} plots layouts 111 (solid) and 116 (dashed). The challenge agent estimated side and end clearances of 9.65 and 36.34\,mm for the returning grasp. Before revision, the maximum tilt among the three upper blocks peaked at $20.75^\circ$ and $20.89^\circ$ at 220\,ms after the fourth opening command. At withdrawal onset (460\,ms), tilt was $16.35^\circ$ and $16.86^\circ$. The first edit (\texttt{fdaca440}) passed both layouts with tilt of $0.025^\circ$ and $0.015^\circ$ at withdrawal onset.

The round-end snapshot (\texttt{882c8493}) also updated pick priorities and passed layouts 135, 139, and 143. Figure~\ref{fig:hero} shows the incoming and round-end programs on separate evaluation layouts 3994880703 (tower) and 3577399778 (both overhangs). Unplaced stock and the arm are hidden where needed to show the structure.

Our later order intervention on the final round-four snapshot (Appendix~\ref{app:edits}) disabled only the upper-layer branch while keeping the balance filter and fallback intact, and was evaluated solely on unfamiliar targets.

\clearpage
\section{Unfamiliar targets and transfer scores}
\label{app:transfer}

\subsection{Target geometry and novelty checks}

Before testing, we excluded 1,886 prior layout groups and checked the four target pairs against 397 recorded development and benchmark geometries without policy inspection or trial runs. We found no matches under planar rigid alignment, within-layer permutation and $180^\circ$ block reversal, normalized proximity (6\,mm and $7^\circ$), or directed contact-graph isomorphism.

\begin{table}[!h]
\centering\small
\caption{Nominal coordinates $(x,y,\theta)$ in millimeters and degrees for at-risk unfamiliar targets. Paired signs denote two symmetric blocks; the final column gives the sole change creating each control.}
\label{tab:geometries}
\begin{tabular*}{\linewidth}{@{\extracolsep{\fill}}lll@{}}
\toprule
Structure & Layers from bottom to top & Control change \\
\midrule
Two feet & $(-7.5,\pm44,90)$ then $(0,0,0)$ & Both feet $x=6$ \\
& $(34,0,90),\,(-10,0,90)$ then $(-18,0,90)$ & \\
Two rails & $(-7.75,0,90)$ then $(0,\pm22,0)$ & Foot $x=2$ \\
& $(-7,0,90),\,(35,0,90)$ then $(-15,0,90)$ & \\
Return overhang & $(-7.25,0,90)$ then $(0,\pm20,0)$ & Foot $x=1$ \\
& $(24,0,0)$ then $(-10,0,90)$ & \\
Split supports & $(0,\pm33.5,0)$ then $(0,\pm42,90)$ & Top pair $x=\pm19$ \\
& $(0,0,0)$ then $(\pm34,0,90)$ & \\
\bottomrule
\end{tabular*}
\end{table}

Full contacts ruled out strictly layer-by-layer orders on all four at-risk targets, while 10\%-shrunk contacts certified feasible sequences (every layer-by-layer order on controls; cross-layer orders on Two feet and Two rails at risk). At nominal poses, no build order balances at-risk Return overhang or Split supports; all four admit static solutions within the 6\,mm scoring tolerance (on Split supports, shifting both posts $+5$\,mm and the right top block $-4$\,mm allows the right end to be placed first).

\subsection{Per-controller transfer matrix}

\begin{table}[!h]
\centering\small
\caption{Transfer outcomes per frozen controller shown as at-risk / control (1 = success, 0 = failure). Identical baseline rows are grouped; total spans all eight targets.}
\label{tab:matrix}
\begin{tabular*}{\linewidth}{@{\extracolsep{\fill}}lccccc@{}}
\toprule
Program & Two feet & Two rails & Return overhang & Split supports & Total \\
\midrule
D0 & 0 / 0 & 0 / 1 & 0 / 1 & 0 / 1 & 3/8 \\
D1-01 to D1-03, each & 0 / 0 & 0 / 1 & 0 / 1 & 0 / 1 & 3/8 \\
D2-01 to D2-03, each & 0 / 0 & 0 / 1 & 0 / 1 & 0 / 1 & 3/8 \\
D3-01 & 1 / 0 & 1 / 1 & 1 / 1 & 0 / 1 & 6/8 \\
D3-02 & 1 / 0 & 1 / 1 & 0 / 1 & 0 / 1 & 5/8 \\
D3-03 & 1 / 0 & 0 / 1 & 1 / 1 & 0 / 1 & 5/8 \\
D4-01 & 1 / 0 & 1 / 1 & 0 / 1 & 0 / 1 & 5/8 \\
D4-02 & 1 / 0 & 1 / 1 & 1 / 1 & 0 / 1 & 6/8 \\
D4-03 & 1 / 0 & 1 / 1 & 1 / 1 & 0 / 1 & 6/8 \\
\bottomrule
\end{tabular*}
\end{table}

On at-risk targets, D3--D4 completed 15/24 builds and D0--D2 completed 0/28 (Table~\ref{tab:matrix}). The 39/52 control successes brought the total across all programs to 54/104.

On Two feet and Two rails, self-directed controllers placed the cap before the outer block on 12/12 at-risk trials and 0/12 controls, versus 0/14 of each for D0--D2. All 13 Two feet controls tipped within 120--150\,ms despite 1.68--2.52\,mm static margins. On Return overhang, the four successful programs applied estimated outward foot shifts of 4.02--5.77\,mm at risk versus $<0.30$\,mm on controls (requiring both pre-release margin proxies in Appendix~\ref{app:intervention} to turn positive and improve by $\ge$2\,mm); no Split supports trial met that criterion.
\clearpage
\section{Interventions on frozen programs}
\label{app:edits}

\subsection{Frozen snapshots and experimental design}

Table~\ref{tab:versions} lists SHA-256 prefixes for all 12 final Python snapshots; D0 begins with \texttt{17e76b2a1f79} and the transfer manifest with \texttt{af11329a6acc}. Shared layout seeds for the four unfamiliar pairs (in the order of Table~\ref{tab:transfer}) were 3514599737, 2644175282, 2518357616, and 708884633.

\begin{table}[!h]
\centering\small
\caption{SHA-256 prefixes of final frozen snapshots. Columns denote independent runs; D0, D3-01, and D4-01 were deployed unchanged on hardware.}
\label{tab:versions}
\begin{tabular*}{\linewidth}{@{\extracolsep{\fill}}llll@{}}
\toprule
Group & Run 01 & Run 02 & Run 03 \\
\midrule
D1 & \texttt{7809f8e91391} & \texttt{c88e2b32d703} & \texttt{ac7c58c4b93b} \\
D2 & \texttt{350ee7427d62} & \texttt{97429ddea0ed} & \texttt{3ba84c846e84} \\
D3 & \texttt{ad44eef40258} & \texttt{15007fd72776} & \texttt{52d0d0325aee} \\
D4 & \texttt{8643ec7ac350} & \texttt{411bad330d7d} & \texttt{33b039b6daeb} \\
\bottomrule
\end{tabular*}
\end{table}

Each of the six self-directed programs contributed six matched comparisons (at-risk and control across three pairs; 36 pairs, 72 trials). Pair order was shuffled, running the full program first in half of the pairs per target. All 72 trials completed and returned scores.

\subsection{Disabling cross-layer counterweighting}

We restricted execution-time slot selection to the lowest unfinished layer while leaving site selection, internal previews, clearance checks, same-layer priorities, fallback logic, and layout-adjustment routines untouched (Table~\ref{tab:edits}). Executed layer sequences were verified from recorded traces.

\begin{table}[!h]
\centering\small
\caption{Edits disabling upper-layer selection. The layout routines in the last column remained active.}
\label{tab:edits}
\begin{tabular*}{\linewidth}{@{\extracolsep{\fill}}lll@{}}
\toprule
Run & Execution-time restriction & Retained layout routine \\
\midrule
D3-01 & Drop next-layer candidates & \texttt{structure.reinforce} \\
D3-02 & Filter to current layer after preview & \texttt{widen\_contacts}, \texttt{rebalance} \\
D3-03 & Test both loads on lowest layer only & \texttt{adjust\_spacing} \\
D4-01 & Skip upper search on layer stall & \texttt{buffered\_slots} \\
D4-02 & Expand only lowest-layer nodes in DFS & \texttt{reinforce\_contacts} \\
D4-03 & Disable interleaving at execution call & \texttt{fit\_layout} \\
\bottomrule
\end{tabular*}
\end{table}

\subsection{Removing relative placement offsets}

On Return overhang, let $x_i$ and $u_i$ denote the nominal and planner-adjusted centers of block $i$ in local coordinates. At the exit of the site planner, using the chosen planar rotation $R$, we restored nominal relative geometry via
\[
d_i = x_i - u_i,\qquad
p_i^{\prime} = p_i + R\left(d_i - \frac{1}{n}\sum_{j=1}^{n} d_j\right).
\]
Subtracting the mean preserves the planned global centroid while retaining the chosen yaw and first pick allocation. We removed all relative offsets, including clearance and contact adjustments, to measure their combined effect on closed-loop performance.

\clearpage
\section{Matched reruns and measured margins}
\label{app:intervention}

\subsection{Support margin at the opening command}

We measure the horizontal signed distance from the upper load center to the support edge along the tipping axis (positive inside the foot). For Figure~\ref{fig:offset}, recorded block corners were projected onto the aligned target's longitudinal and vertical axes, registering each build by placement sequence (using the later cap for registration only). The load center averages the two rails and the fourth block while still held by the gripper. Relative to the offset-removed copy, D3-01 shifted the support edge 5.65\,mm outward and the load center 2.44\,mm inward, a net margin gain of 8.09\,mm before rounding.

\subsection{Pre-release command proxies versus simulated margins}

To check whether the commands predicted the observed offsets before release, we projected each block to its commanded destination using its pose relative to the tool before grasping and during descent. Across 24 estimates on Return overhang, mean absolute errors against simulated opening-command margins were 0.17 and 0.10\,mm, respectively. Every error was below 0.25\,mm (Table~\ref{tab:margins}).

\begin{table}[!h]
\centering\small
\caption{At-risk Return overhang support margins (mm): full program / offsets-removed copy. The rightmost column lists final maximum planar position error (mm) for successful builds.}
\label{tab:margins}
\begin{tabular*}{\linewidth}{@{\extracolsep{\fill}}lcccc@{}}
\toprule
Program & Before grasp & In gripper & At command & Final error \\
\midrule
D3-01 & $+6.09\,/\,-2.37$ & $+5.87\,/\,-2.31$ & $+5.91\,/\,-2.17$ & 5.77 \\
D3-02 & $-2.20\,/\,-2.45$ & $-2.32\,/\,-2.34$ & $-2.21\,/\,-2.20$ & --- \\
D3-03 & $+4.28\,/\,-2.45$ & $+4.08\,/\,-2.35$ & $+4.15\,/\,-2.24$ & 4.84 \\
D4-01 & $-2.67\,/\,-2.65$ & $-2.55\,/\,-2.60$ & $-2.44\,/\,-2.46$ & --- \\
D4-02 & $+3.03\,/\,-2.40$ & $+3.09\,/\,-2.29$ & $+3.15\,/\,-2.17$ & 4.02 \\
D4-03 & $+5.09\,/\,-2.69$ & $+4.81\,/\,-2.61$ & $+4.91\,/\,-2.50$ & 4.56 \\
\bottomrule
\end{tabular*}
\end{table}

D3-02 and D4-01 failed Return overhang in both versions; the other four succeeded only with offsets intact. All six programs passed Two feet and Two rails at risk in full mode and failed both under order restriction. Across all versions, Two feet controls failed (0/12) while Two rails and Return overhang controls succeeded (24/24).

\subsection{Rerun agreement and sensitive pairs}

Full-program reruns reproduced 35 of 36 initial transfer outcomes. In the initial Two rails trial with D3-03, the stack tipped 320\,ms after step six with a margin of $+2.71$\,mm. D3-03 completed the build in the rerun. Both runs used identical scene files, picks, layer sequences, and grasp classes. The initial overhead images differed slightly.

On Two rails, the full and restricted versions of D4-03 diverged at step one, selecting different first blocks rotated by $50^\circ$. In each of the ten remaining at-risk comparisons, the build succeeded with the full planner and failed under the order restriction. In two restricted runs on Two rails (D3-01 and D4-03), the stacks tipped at margins of $+0.44$ and $+0.73$\,mm, respectively.

\clearpage
\section{Physical trial records}
\label{app:hardware}

\subsection{Field protocol and trial counts}

For each of three frozen controllers, we ran three attempts per at-risk target and one per control on Two rails and Return overhang (24 trials total; Table~\ref{tab:selection}). A build counted as successful if the completed structure remained standing after the gripper withdrew.

\begin{table}[!h]
\centering\small
\caption{Physical trials on PiPER across the two unfamiliar pairs. Per-controller outcomes appear in Table~\ref{tab:field}.}
\label{tab:selection}
\begin{tabular*}{\linewidth}{@{\extracolsep{\fill}}lccccc@{}}
\toprule
& \multicolumn{4}{c}{Attempts} & \\
\cmidrule(lr){2-5}
Target & D0 & D3-01 & D4-01 & All & Successes / attempts \\
\midrule
Two rails, at risk & 3 & 3 & 3 & 9 & 5/9 \\
Two rails, control & 1 & 1 & 1 & 3 & 3/3 \\
Return overhang, at risk & 3 & 3 & 3 & 9 & 2/9 \\
Return overhang, control & 1 & 1 & 1 & 3 & 3/3 \\
\midrule
Total & 8 & 8 & 8 & 24 & 13/24 \\
\bottomrule
\end{tabular*}
\end{table}

\subsection{Commands and wrist frames}

The PiPER runner retained manual start confirmation, hardware joint limits, and the 0.015\,rad per-tick step cap. Controllers observed only the overhead camera, while the wrist camera rotated with the gripper. Table~\ref{tab:frames} indexes the wrist frames shown in Figure~\ref{fig:wrist}.

\begin{table}[!h]
\centering\small
\caption{Zero-based wrist video frame indices in Figure~\ref{fig:wrist}, grouped by recording start time (local time) and associated placement step.}
\label{tab:frames}
\begin{tabular*}{\linewidth}{@{\extracolsep{\fill}}lllll@{}}
\toprule
Target & Program & Start time & Frame indices & Placements \\
\midrule
Two rails & D0 & 12:37:21 & 1485, 1521 & 5, 5 \\
Two rails & D4-01 & 12:41:17 & 1555, 1980 & 5, 6 \\
Return overhang & D0 & 13:13:35 & 1236 & 4 \\
Return overhang & D3-01 & 13:14:57 & 1215 & 4 \\
\bottomrule
\end{tabular*}
\end{table}

Relative to the opening command, the first two rows show frames at 0.00 and 1.20\,s after step 5 (D0) and at 1.35\,s after step 5 and 1.73\,s after step 6 (D4-01, stack standing). D4-01 executed layer sequence \texttt{1-2-2-3-4-3} on the at-risk target and \texttt{1-2-2-3-3-4} on the control. D0 tipped after step 5 on hardware and after step 4 in simulation.

\clearpage
\subsection{Planned support margin and release outcomes}

On Return overhang, the commanded center of the foot relative to the rail midpoint was $-7.25$\,mm for D0 and $+0.75$\,mm for D3-01. The latter program shifted the foot and rails by 4\,mm each in opposite directions. The center of the upper load was at $+8$\,mm in this coordinate system and the foot had a half-width of 12.85\,mm. The planned margins in Figure~\ref{fig:wrist} therefore follow directly from the commands.
\[
\begin{aligned}
\text{D0}\qquad & -7.25 + 12.85 - 8 = -2.4\,\mathrm{mm},\\
\text{D3-01}\qquad & +0.75 + 12.85 - 8 = +5.6\,\mathrm{mm}.
\end{aligned}
\]

Contact positions at release, which would help distinguish placement errors from disturbances during gripper opening, were not measured.

\begin{figure}[!h]
\centering
\includegraphics[width=\linewidth]{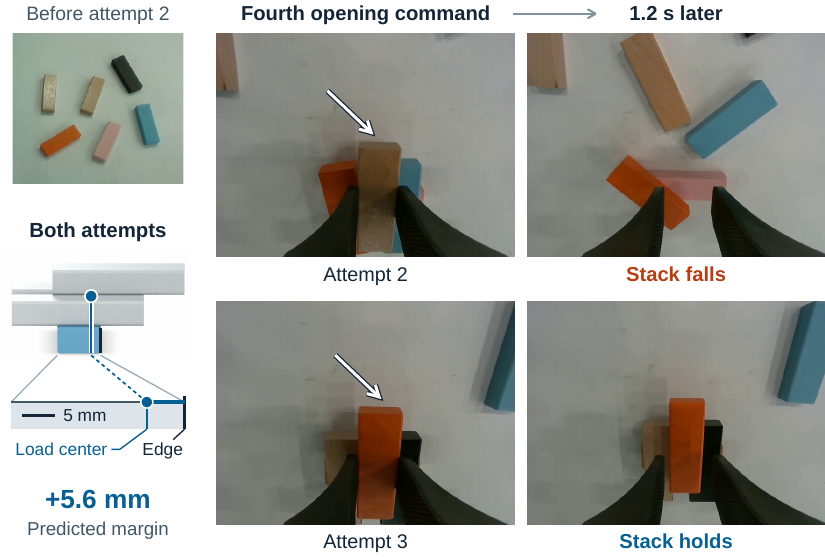}
\caption{D3-01 on Return overhang. Both command logs predict a $+5.6$\,mm margin (detail enlarged $4\times$). The overhead crop precedes attempt 2. Arrows mark the fourth block near the opening command and 1.2\,s later. The lower right frame also appears in Figure~\ref{fig:wrist}.}
\label{fig:failure}
\end{figure}

Both attempts in Figure~\ref{fig:failure} had a planned margin of $+5.6$\,mm. The stack fell at the fourth release in attempt 2 and remained standing to receive the cap in attempt 3.
\end{document}